\documentclass[10pt,twocolumn,letterpaper]{article}
\PassOptionsToPackage{table}{xcolor}
\usepackage[pagenumbers]{cvpr}
\usepackage{booktabs}
\usepackage{arydshln}
\usepackage[table]{xcolor}
\usepackage{caption}
\usepackage{multirow}
\usepackage{array}
\usepackage{mathtools}
\usepackage{tikz}
\usetikzlibrary{arrows.meta,positioning,calc,fit}
\usepackage{microtype}
\usepackage{enumitem}
\usepackage{placeins}
\newif\ifdraftnotes
\draftnotestrue
\definecolor{draftorange}{RGB}{143,76,0}

\definecolor{cvprblue}{rgb}{0.21,0.49,0.74}
\usepackage[pagebackref,breaklinks,colorlinks,allcolors=cvprblue]{hyperref}
\usepackage[capitalize,noabbrev]{cleveref}
\newcommand{\authoremail}[1]{\href{mailto:#1}{\nolinkurl{#1}}}
\def\confName{CVPR}
\def\confYear{2027}
\title{Seeing Objects Is Not Enough: Mitigating Relation Hallucinations\\in Vision-Language Models}
\author{
  Pengfei Wu\textsuperscript{1}\enspace
  Dazhao Du\textsuperscript{1}\enspace
  Zile Wang\textsuperscript{1}\enspace
  Xiaoyi Pang\textsuperscript{1}\enspace
  Jingcai Guo\textsuperscript{2}\enspace
  Jie Zhang\textsuperscript{1}\enspace
  Song Guo\textsuperscript{1} \\
  {\normalsize\textsuperscript{1}The Hong Kong University of Science and Technology\quad
  \textsuperscript{2}The Hong Kong Polytechnic University} \\
  {\small
    \authoremail{pwuaq@connect.ust.hk}\quad
    \authoremail{dduab@connect.ust.hk}\quad
    \authoremail{zwangox@connect.ust.hk}} \\
  {\small
    \authoremail{xypang@ust.hk}\quad
    \authoremail{jc-jingcai.guo@polyu.edu.hk}\quad
    \authoremail{csejzhang@ust.hk}\quad
    \authoremail{songguo@cse.ust.hk}}
}
\begin{document}
\maketitle
\begin{abstract}
Vision-language models are widely used across domains, but visual hallucinations continue to limit their reliability. Although many prior studies have focused on mitigating object hallucinations, relation judgments pose a greater challenge because recognizing two objects does not by itself reveal how they are related. Many real-world visual tasks require models to understand how objects interact or are arranged in a scene, yet models can misjudge these relations even when they correctly identify the objects involved. We found that two attention signals help distinguish true relations from false ones. One measures attention from the tokens describing the relation to the image tokens, and the other measures attention from the answer position to those same text tokens. In some cases, these signals indicate the correct answer even when the model’s final prediction is wrong. Therefore we propose a simple but effective method that selects and calibrates these signals on a small set of labeled examples, then uses them to correct the model’s final predictions. The method requires no language model training, no external vision tools, and no extra forward passes at inference time. Experiments on a range of benchmarks show that our method improves the accuracy of relation judgments across several recent open-source VLMs.
\end{abstract}

\section{Introduction}
\label{sec:introduction}

Large vision--language models (LVLMs) have proven effective across a wide range of tasks (e.g., image captioning, visual question answering, and document understanding)~\cite{gemini25,internvl35,qwen3vl,openai2026terra,anthropic2026fable52}. However, these models sometimes generate plausible descriptions or answers that the image does not support, and such visual hallucinations limit their reliability in real-world applications~\cite{ZINA,pvfhbench,CDH-bench}.

\begin{figure}[t]
    \centering
    \vspace*{2mm}  
    \includegraphics[width=\linewidth]{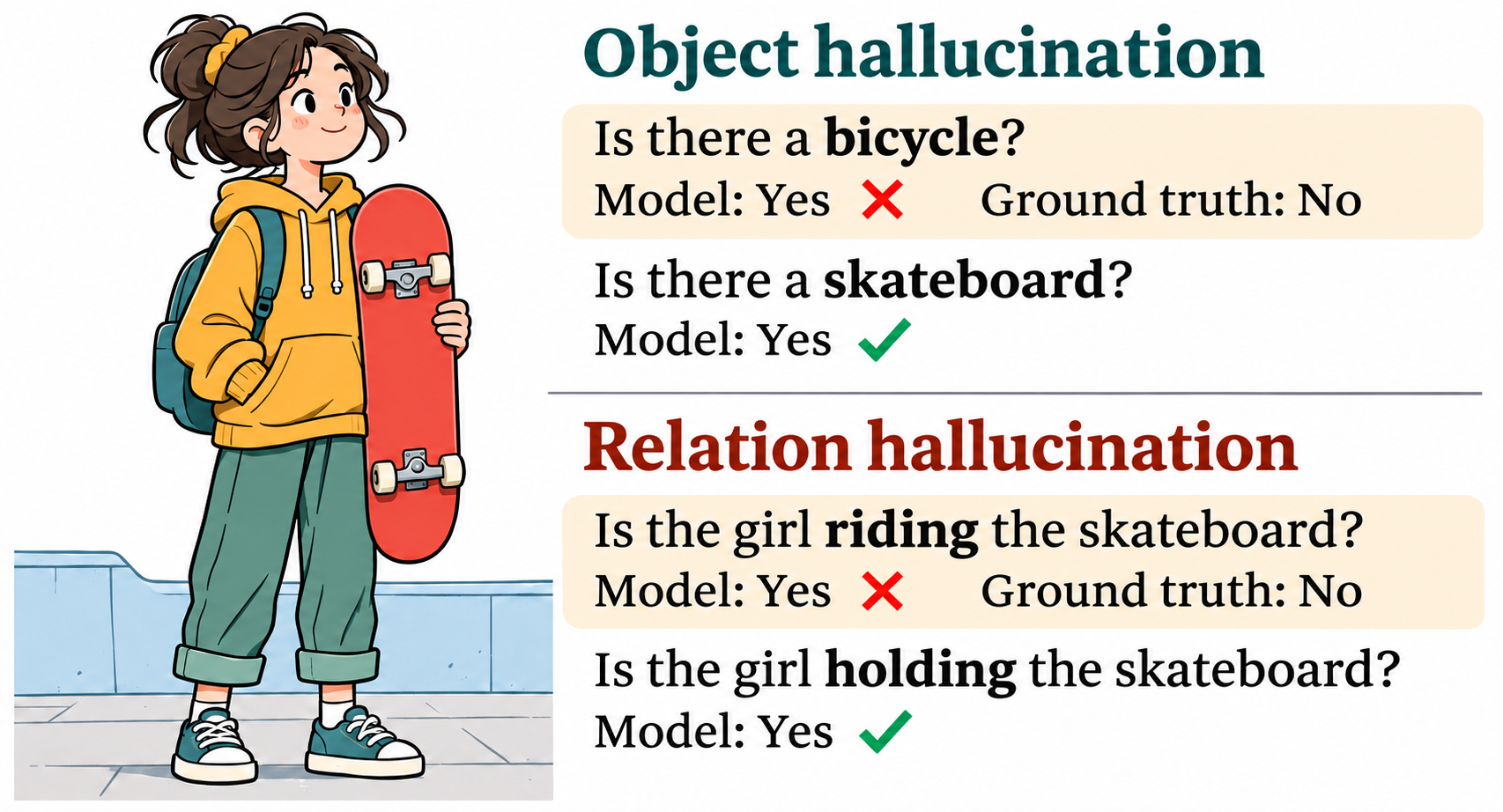}
    \caption{\textbf{Object and relation hallucinations in the same scene.}
    In the upper panel, the model reports a bicycle that is absent from the image.
    In the lower panel, it incorrectly judges that the girl is riding the skateboard,
    although she is holding it in her hand.}
    \label{fig:relation-example}
\end{figure}

\begin{figure}[t]
    \centering
    \includegraphics[width=\linewidth]{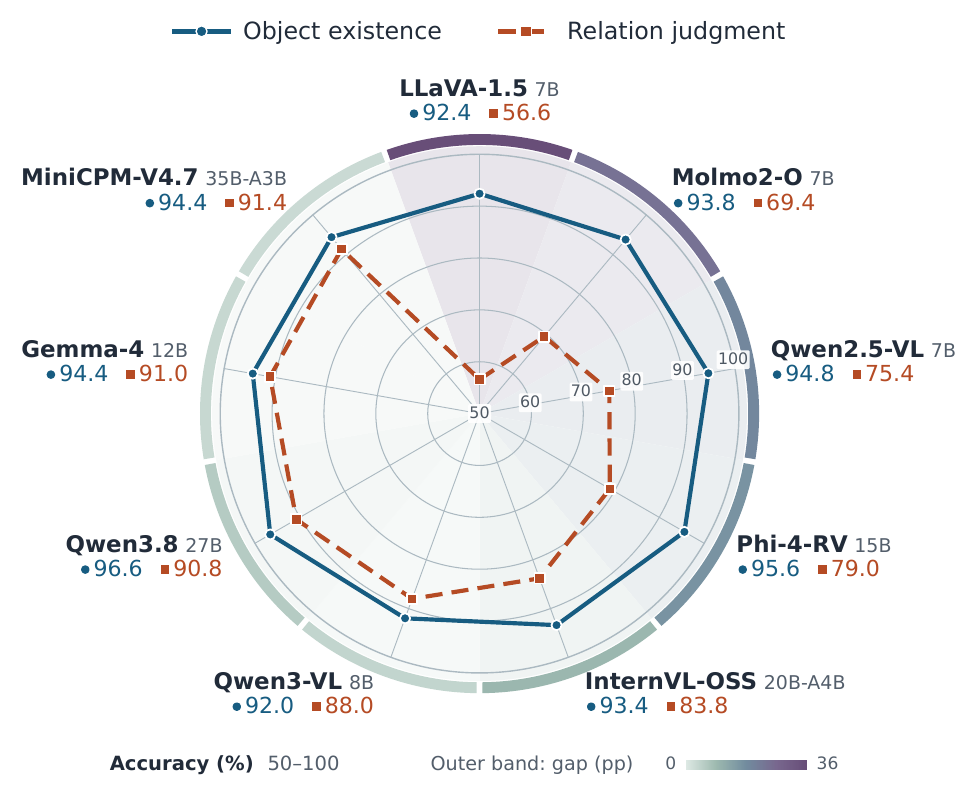}
    \caption{All nine models are less accurate on relation questions than on object-existence questions in AMBER~\cite{AMBER}. We randomly sampled 500 questions per task and evaluated every model on the same questions. The outer band shows the accuracy gap in percentage points, with darker colors indicating larger gaps.}
    \label{fig:background}
\end{figure}

Much of the work on visual hallucinations in LVLMs has focused on \emph{object hallucinations}, such as when a model reports an object that is absent from the image~\cite{pope,vcd,dash}. In practice, even when a model correctly identifies the objects in an image, it may still misjudge how they are related~\cite{Rbench}. We refer to such errors as \emph{relation hallucinations}. Figure~\ref{fig:relation-example} illustrates the distinction between these two types of hallucination. The upper panel shows an \emph{object hallucination}, in which the model misjudges which objects are present. The lower panel shows a \emph{relation hallucination}, in which the model misjudges how two objects are related. We compare several LVLMs on object-existence and relation questions from AMBER~\cite{AMBER}.
As shown in Figure~\ref{fig:background}, all nine models are less accurate on AMBER~\cite{AMBER} when judging relations between objects than when identifying whether an object is present. This gap ranges from 3.0 to 35.8 percentage points and persists even in frontier open-source LVLMs, this makes mitigating relation hallucinations an important step toward more reliable visual understanding in LVLMs.

Why is it easier for LVLMs to identify objects than to tell how they are related? We hypothesize that two factors contribute to this gap. First, even when a model correctly identifies both objects, it may struggle to locate and combine the visual cues that distinguish one relation from another. We refer to this challenge as the \textbf{Difficulty in grounding relations}. In Figure~\ref{fig:relation-example}, the skateboard can be recognized within a specific image region, whereas distinguishing \emph{holding} from \emph{riding} requires it to consider the girl’s grip on the board together with the position of her feet relative to it. Second, because both \emph{holding} and \emph{riding} are plausible relations between a girl and a skateboard, the model may accept \emph{riding} even though the image shows the girl holding the board. We refer to this tendency as \textbf{reliance on relation priors}. R-Bench~\cite{Rbench} provides support for this hypothesis by linking relation hallucinations to three types of co-occurrence: relation–relation, subject–relation, and relation–object. In the analysis section, we investigate these two hypotheses by analyzing the models’ attention patterns and their responses to relation questions.

Our analysis identifies two attention-based signals in selected heads that help distinguish visually supported relations from unsupported ones. We extract both signals during the model’s forward pass using the \emph{relation span}, the portion of the input text containing the subject, relation, and object. The first signal captures how tokens in this span attend to the image as the model processes the description, providing a measure of visual attention during relation grounding. The second signal is motivated by the possibility that the model may infer a familiar relation from the objects alone. To examine how much attention the model gives to the stated relation when preparing its answer, we measure the mean attention weight from the position used to predict the answer to the tokens in the relation span. 

To refine the model's relation judgments, we select attention heads whose
signals help explain the gap between its predicted probabilities and the
ground-truth labels. On a small labeled calibration set, we select five
heads for each signal and average their scores after aligning their
directions. A lightweight logistic regression combines the resulting
\textsc{Visual} and \textsc{Text} scores with the model's original
decision margin. At inference time, a single forward pass through the
frozen LVLM provides all three inputs. Across four open-source LVLMs
and three relation benchmarks, our method outperforms standard inference
and all three mitigation baselines in all 12 comparisons. Combining the
two signals also yields higher mean accuracy than either signal alone
on each benchmark.

\section{Related Work}
\label{sec:related_work}

\noindent\textbf{Evaluating relation hallucinations.}
POPE~\cite{pope} evaluates object hallucinations by asking whether a named object is present in an image. AMBER~\cite{AMBER} evaluates object existence, attributes, and relations within a common benchmark. Benchmarks dedicated to relations examine these errors in greater detail. R-Bench~\cite{Rbench} evaluates relations at both the image and instance levels and finds that models can incorrectly endorse a relation that frequently co-occurs with a given subject or object. Reefknot~\cite{reefknot} constructs questions from Visual Genome triplets and distinguishes perceptive relations, such as \emph{behind}, from cognitive relations, such as \emph{eating}. MMRel~\cite{mmrel} includes unusual object interactions that test whether a model can recognize a relation even when it conflicts with familiar associations. We focus on binary relation judgments, where the model must decide whether an image supports a given relation description.

\begin{table}[t]
\centering
\small
\setlength{\tabcolsep}{3pt}
\resizebox{\columnwidth}{!}{%
\begin{tabular}{@{}lccccc@{}}
\toprule
False statement
& \shortstack{Qwen3-VL\\8B}
& \shortstack{InternVL3.5\\8B}
& \shortstack{Qwen3.5\\9B}
& \shortstack{Qwen2.5-VL\\7B}
& \shortstack{Qwen3.8\\27B} \\
\midrule
Plausible false    & 25.2 & 31.4 & 26.6 & 25.8 & 43.6 \\
Implausible false &  0.4 &  2.8 &  0.6 &  2.6 &  0.6 \\
\bottomrule
\end{tabular}%
}
\caption{Yes response rates (\%) on 500 images from
REEF-KNOT. Plausible negatives use official No labels;
Implausible negatives are constructed by replacing the relation with a semantically incompatible relation. For each image, the presence of both objects is supported. Models more often accept plausible false relations.}
\label{tab:plausibility-yes-rates}
\end{table}

\noindent\textbf{Detecting hallucinations from internal signals.}
Prior work has examined both attention weights and hidden representations for evidence that a prediction is grounded in the image. \emph{Devils in Middle Layers}~\cite{devils} uses middle-layer attention to image tokens to detect hallucinated object mentions in generated descriptions. A visual logit lens~\cite{visuallogitlens} probes whether intermediate image representations support an object name, while ContextualLens~\cite{ContextualLens} compares the contextual embedding of a generated answer with individual image patches. GLSim~\cite{GLSim} combines global and local similarity scores and extends its analysis to relations by averaging token scores over relation spans in generated captions. InsLen~\cite{InsLen} incorporates instruction representations to assess the visual and contextual support for an object mention. Our analysis focuses on the subject--relation--object span in the input question. For the visual signal, we measure the attention weight each token in the span assigns to the image and average across the span. For the answer-side signal, we measure the mean attention weight from the position used to predict the answer to those same tokens. We compare each signal with existing detection scores on the task of distinguishing visually supported relations from unsupported ones in section 5.3.

\noindent\textbf{Mitigating visual hallucinations.}
Training-based methods such as RLHF-V~\cite{rlhfv} use human corrections to fine-tune the model, giving greater weight to edited response segments during preference optimization. At inference time, VCD~\cite{vcd} contrasts predictions from original and distorted images, while CORAL~\cite{CORAL} uses paired perturbations of visual features to control false discoveries among object predictions. Other methods intervene directly in decoding or attention. OPERA~\cite{opera} penalizes candidate continuations when attention concentrates on an earlier generated token and can backtrack to revise the continuation. AllPath~\cite{interveneallpaths} identifies heads along image-to-text and text-to-text pathways and rescales their outputs. For relation judgments specifically, Reefknot's Detect-Then-Calibrate method~\cite{reefknot} uses output entropy to flag uncertain predictions and recalibrates them using predictions from different layers. Relation-aware Visual Enhancement~\cite{rve} identifies heads whose visual attention changes when an action verb is replaced and uses them to strengthen attention to action-relevant regions. For each signal, we select heads whose attention scores help explain the model's prediction errors on a small calibration set. Our correction algorithm then fuses the visual and answer-side signals to adjust the model's final relation judgment at inference time. On held-out data, this fusion yields higher answer accuracy than either signal alone.

\section{Analysis}
\label{sec:analysis}

\begin{figure}[t]
    \centering
    \includegraphics[width=\linewidth]{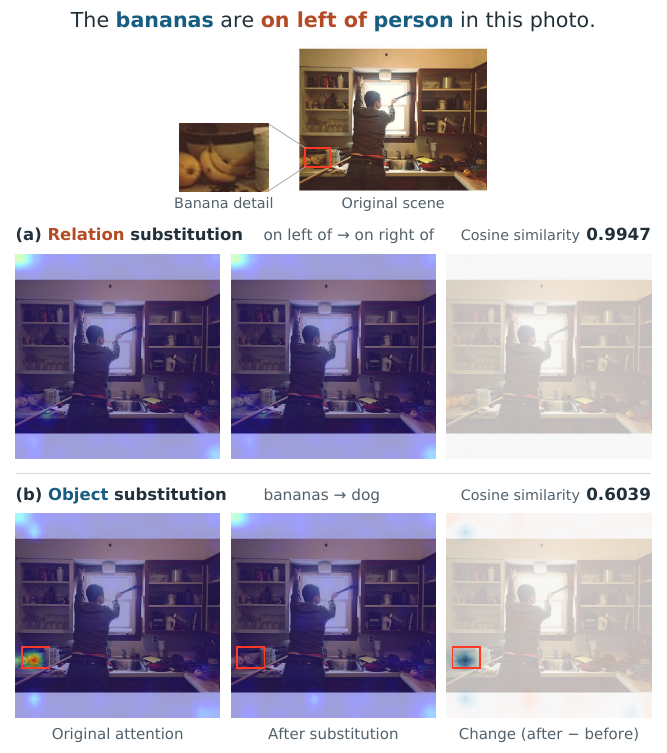}
    \caption{\textbf{Visual attention under substitution.}
    (a) Reversing the spatial relation yields similar attention maps
    (cosine similarity 0.9947).
    (b) Replacing \emph{bananas} with \emph{dog} removes the peak over
    the bananas (red box). The two maps have a cosine similarity of 0.6039.}
    \label{fig:relation-object-attention-case}
\end{figure}

In Section~\ref{sec:introduction}, we hypothesize that \textbf{difficulty in grounding relations} and \textbf{reliance on relation priors} help explain why LVLMs find it harder to judge relations between objects than to identify the objects themselves. To test these hypotheses, we conduct a series of controlled experiments in which we vary the description while holding the image fixed and examine how the model's visual attention and answers change.
\begin{figure}[t]
    \centering
    \includegraphics[width=\linewidth]{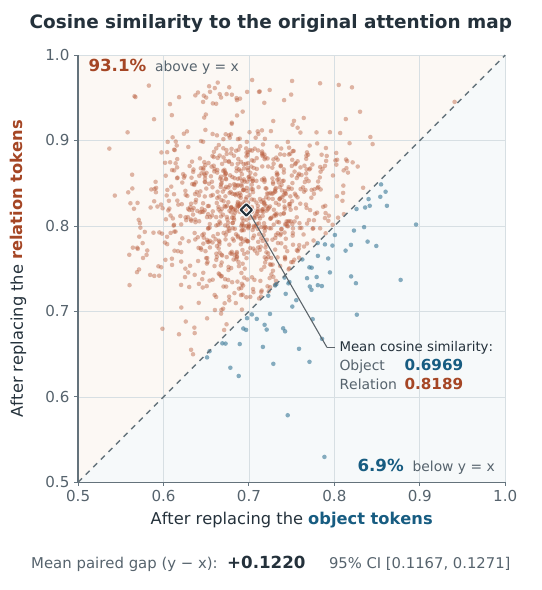}
    \caption{\textbf{Visual attention after object and relation substitution.}
    For 93.1\% of 1,000 Reefknot images, Qwen3-VL-8B's attention map remains more similar to the original after replacing the relation than after replacing the second object.}
    \label{fig:relation-object-attention-scatter}
\end{figure}
\paragraph{How do models ground objects and relations in an image?}
In Figure~\ref{fig:relation-object-attention-case}, the bananas occupy a small region of the image. When the model reads \emph{bananas}, the corresponding tokens attend strongly to the region occupied by the fruit. If we replace \emph{bananas} with \emph{dog}, because there is no dog in the image to ground the new term, the concentration of attention over the bananas disappears. Grounding the relation, however, requires comparing the positions of the bananas and the person. Although \emph{on left of} correctly describes the scene, no single image region corresponds to the relation itself. When we replace \emph{on left of} with \emph{on right of}, the description becomes false, yet the two relation phrases draw attention to nearly the same regions so the model perhaps can not distinguish the two relations. In this example, attention from \emph{bananas} points directly to visual evidence of the fruit's presence. By contrast, neither relation-token attention map reveals a localized cue to the spatial relation between the bananas and the person. This lack of relation-specific localization may explain why \emph{left of} and \emph{right of} yield nearly indistinguishable attention maps despite describing opposite relations.

We next ask whether this pattern holds across images. For each of 1,000 randomly sampled images from Reefknot, we compare two edits to the original question. One replaces the relation and the other replaces the second object. For each edit, we measure the cosine similarity between Qwen3-VL-8B's attention maps for the original and replacement tokens. The maps are more similar after replacing the relation than after replacing the object on 93.1\% of images (Figure~\ref{fig:relation-object-attention-scatter}). Mean similarity is 0.8189 for relation substitutions and 0.6969 for object substitutions. Thus, the pattern observed in the example above holds for most images.

\paragraph{How much does the model rely on priors when answering?}

When the model recognizes both objects in the image, it may accept a plausible relation between them even when the image does not support it. We refer to this tendency as \emph{reliance on relation priors}. To examine whether the model accepts false claims about relations more often than false claims about object presence, we select 500 questions for which both the ground-truth answer and the model's original answer are \emph{yes}. From each question, we construct three variants. Each variant changes only one element of the subject--relation--object triple. The first replaces the subject and the second replaces the object, in both cases with an entity absent from the image. The third keeps both entities but replaces the relation with one that does not hold between them. Although the correct answer changes to No in all three cases, the model retains its original Yes answer more often after a relation edit than after either entity replacement (Table~\ref{tab:yes-persistence}).

\begin{table}[t]
    \centering
    \small
    \setlength{\tabcolsep}{4pt}
    \renewcommand{\arraystretch}{1.08}
    \begin{tabular}{@{}lrrr@{}}
        \toprule
        \textbf{Model} & \textbf{Subject} & \textbf{Object} & \textbf{Relation} \\
        \midrule
        Qwen3-VL-8B-Instruct   & 5.0 & 2.4 & \textbf{17.0} \\
        InternVL3.5-8B         & 3.8 & 2.4 & \textbf{13.4} \\
        Qwen3.5-9B             & 1.8 & 2.0 & \textbf{8.4}  \\
        Qwen2.5-VL-7B-Instruct & 1.8 & 1.4 & \textbf{14.8} \\
        Qwen3.8-27B            & 4.2 & 3.4 & \textbf{34.6} \\
        \bottomrule
    \end{tabular}
    \caption{\textbf{Persistence of \emph{Yes} answers on AMBER.}
    For each model, we select 500 contact-relation questions for which both
    the ground truth and the initial prediction are \emph{Yes}. We report
    how often the model still answers \emph{Yes} after replacing either
    entity with an absent one or negating the relation.}
    \label{tab:yes-persistence}
\end{table}

To examine relation priors more directly, we compare two false descriptions of a same image. Both refer to the same two visible objects, but one describes a familiar relation between them and the other an implausible one. Consider an image of a person driving a car. A person might plausibly be \emph{repairing the car} and would be unlikely to be \emph{eating the car}, yet neither description is true of this image. As shown in Table~\ref{tab:plausibility-yes-rates}, the model answers \emph{yes} more often for the plausible relation. This preference may reflect the distribution of relations in the pretraining data. If the model frequently encounters two objects in a particular relation during pretraining, it may be more likely to judge that relation as true when both objects appear in an image, even when the relation itself is absent.

Our analysis suggests that relations are harder to ground visually than
objects. When an edit makes a true description false, the model also retains its
original \emph{yes} more often after relation negation than after object
replacement. For the same pair of visible objects, it accepts plausible
false relations more often than implausible ones, suggesting that
relation priors influence its judgment.

To address these two challenges, we extract two complementary attention
signals. The difficulty of grounding relations motivates the
\textsc{Visual} branch, which tracks how the model attends to the image
when interpreting a relation. The model's potential reliance on relation
priors motivates the \textsc{Text} branch, which tracks how much attention
it gives to the stated relation when forming its answer. We combine both
signals with the model's original score to help correct errors in its
relation judgments.

\section{Method}
\label{sec:method}

\begin{figure*}[t]
    \centering
    \includegraphics[width=\textwidth]{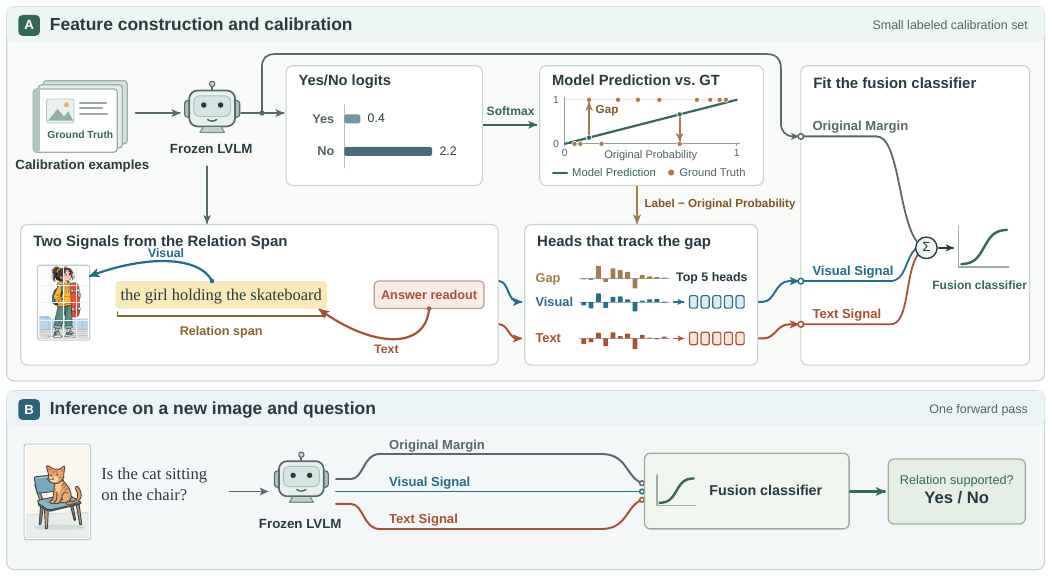}
    \caption{\textbf{Method overview.}
    (A) On the calibration set, we select five heads per branch whose
    attention signals track the gap between the model's predicted probability
    and the ground-truth label. We then fit a logistic regression classifier that combines the
    visual and text signals with the original decision margin.
    (B) At inference, a single forward pass provides all three inputs
    to the logistic regression classifier.}
    \label{method-overview}
\end{figure*}

Our method extracts two attention signals anchored to the same relation
span. For each of the \textsc{Visual} and \textsc{Text} branches,  we extract
an attention signal that complements the model's original prediction. We then combine the two
signals to refine the model's judgment
(Figure~\ref{method-overview}).

\subsection{Problem Formulation and Signal Extraction}
\label{sec:relation-signal-extraction}

\paragraph{Problem formulation.}
Given an image $V_i$ and a question $Q_i$, a large vision--language
model $\mathcal M$ judges whether the image supports the relation
stated in the question. Each example in the dataset $\mathcal D$ is
a triple $(V_i,Q_i,y_i)$, where the ground-truth label $y_i$ is \emph{yes}
if the relation holds in the image and \emph{no} otherwise. We use a small
labeled subset $\mathcal C \subseteq \mathcal D$ for calibration.

\paragraph{Signal extraction from the relation span.}
We define the \emph{relation span} $T_i$ as the contiguous span of
tokens in $Q_i$ that contains the subject, predicate, and object.
For each token in the relation span, we sum its attention weights over all image tokens. The \textsc{Visual} signal averages these sums across the span, the \textsc{Text} signal measures the mean attention the answer position assigns to those same
span tokens.

Let $\mathcal V_i$ denote the visual token positions for image $V_i$,
and let $q_i$ be the last input position, from which $\mathcal M$
predicts its first answer token. For each head $h$ in a standard
self-attention layer, let $A_{ih}[u,v]$ denote its post-softmax
attention weight from query position $u$ to key position $v$.
The two signals for head $h$ are

\begin{equation}
\begin{aligned}
x_{ih}^{\mathrm{visual}}
  &= \frac{1}{|T_i|}
     \sum_{t\in T_i}\sum_{v\in\mathcal V_i} A_{ih}[t,v], \\
x_{ih}^{\mathrm{text}}
  &= \frac{1}{|T_i|}
     \sum_{t\in T_i} A_{ih}[q_i,t].
\end{aligned}
\label{eq:relation-attention-signals}
\end{equation}

Both signals use the model's native attention weights and average over
the same relation span. Before aggregating signals within each branch,
we use calibration-set AUROC to set the sign of each selected head's
signal so that higher values favor visually supported relations.

\subsection{Selecting Heads That Complement the Model's Predictions}
\label{sec:relation-residual-selection}

On the calibration set $\mathcal C$, we first use the model's original
output logits to estimate the probability that each stated relation
holds. We then compare each estimate with its ground-truth label and select
heads whose attention signals can help narrow the gap between them.

\paragraph{Selecting heads that complement the model's predictions.}
For each example $i$ in the calibration set $\mathcal C$, let $p_i$
denote the probability that the model assigns to \emph{Yes} and
$1-p_i$ the probability it assigns to \emph{No}. We measure the gap
between the model's prediction and the ground-truth label $y_i$ by
the signed residual
\begin{equation}
r_i = y_i - p_i.
\label{eq:relation-residual}
\end{equation}
The sign of $r_i$ indicates whether $p_i$ needs to increase or
decrease, and its magnitude indicates by how much.

We use these residuals to find heads whose attention signals can
help narrow this gap. Within each branch, let $v_{ih}$ be the
attention signal of head $h$ on example $i$, standardized across
the calibration set. We score each head by
\begin{equation}
R_h =
\frac{\left|\sum_{i\in\mathcal C} r_i v_{ih}\right|}
     {\sqrt{1+\sum_{i\in\mathcal C} p_i(1-p_i)v_{ih}^{2}}}.
\label{eq:relation-head-selection}
\end{equation}
The absolute value allows a signal to align with the residuals in
either direction. We retain the five highest-scoring heads in each
of the \textsc{Visual} and \textsc{Text} branches.

\subsection{Branch Aggregation and Signal Fusion}
\label{sec:relation-signal-fusion}

\paragraph{Constructing the branch scores.}
We average the signals from the $K$ selected heads in each branch
($K=5$ in our experiments). Let $H_{\mathrm{text}}$ and
$H_{\mathrm{visual}}$ denote the heads selected for the two branches,
and let $\widetilde{x}_{ih}$ denote a head's signal after
standardization and sign alignment on the calibration set.
The two branch scores are
\begin{equation}
\begin{aligned}
z_i^{\mathrm{text}}
&= \frac{1}{K}\sum_{h\in H_{\mathrm{text}}}
   \widetilde{x}_{ih}^{\mathrm{text}}, \\
z_i^{\mathrm{visual}}
&= \frac{1}{K}\sum_{h\in H_{\mathrm{visual}}}
   \widetilde{x}_{ih}^{\mathrm{visual}}.
\end{aligned}
\label{eq:relation-branch-score}
\end{equation}

\paragraph{Combining the signals with the model's prediction.}
We combine the two branch scores with the model's original decision
margin $m_i$, the difference between its \emph{Yes} and \emph{No}
logits. Together, they form the input to the fusion classifier,
\begin{equation}
\mathbf{f}_i =
\bigl(m_i,\ z_i^{\mathrm{text}},\ z_i^{\mathrm{visual}}\bigr)^\top.
\label{eq:relation-fusion-input}
\end{equation}
We standardize the three inputs on the calibration set to obtain
$\widetilde{\mathbf{f}}_i$. Using the labels from the same set, we
fit a logistic regression that weights the two attention signals
alongside the model's original margin. The resulting probability
that the image supports the stated relation is
\begin{equation}
\hat{p}_i = \sigma\!\left(\beta +
\mathbf{w}^{\top}\widetilde{\mathbf{f}}_i\right).
\label{eq:relation-calibration}
\end{equation}

\paragraph{Inference.}
At test time, we keep the selected heads, normalization statistics,
and fusion weights fixed. If the required signals are unavailable,
we retain the model's original answer. Otherwise, the final answer
is \emph{Yes} if $\hat{p}_i \geq 0.5$ and \emph{No} if
$\hat{p}_i < 0.5$.

\section{Experiments}
\label{sec:experiments}

We evaluate our method on four frontier open-source LVLMs across three
benchmarks for visual relation judgments. It achieves higher accuracy
than standard inference and three representative hallucination
mitigation methods in all 12 model--benchmark comparisons. Our
ablation studies show that combining the \textsc{Visual} and \textsc{Text}
signals yields higher mean accuracy than either signal alone on each
benchmark. For identifying visually supported relations, the \textsc{Text}
signal alone and the equal-weight mean of the two signals each achieve
higher AUROC than all seven existing scores we evaluate. Finally, we
examine why we use the relation span by extracting the same signals
from an equal number of randomly sampled question tokens and comparing
answer accuracy.

\begin{table*}[t]
\centering
\small
\setlength{\tabcolsep}{3pt}
\renewcommand{\arraystretch}{1.05}
\begin{tabular*}{\linewidth}{@{\extracolsep{\fill}}llrrrrr@{}}
\toprule
\multirow{2}{*}{\textbf{Dataset}} & \multirow{2}{*}{\textbf{Method}}
& \multicolumn{4}{c}{\textbf{LVLM}} & \multirow{2}{*}{\textbf{Avg.}} \\
\cmidrule(lr){3-6}
& & Qwen3-VL-8B & InternVL3.5-8B & Qwen3.5-9B & Qwen3.8-27B & \\
\midrule
\multirow{5}{*}{Reefknot}
 & Base & 68.57 & 68.18 & 70.87 & 70.81 & 69.61 \\
 & VCD  & 68.28 & 67.27 & 68.24 & 69.94 & 68.43 \\
 & RVE  & 68.71 & 67.98 & 70.85 & 70.89 & 69.61 \\
 & DTC  & 70.21 & 69.60 & 71.55 & 69.92 & 70.32 \\
 & \textbf{Ours} & \textbf{76.68} & \textbf{76.58}
 & \textbf{73.10} & \textbf{75.43} & \textbf{75.45} \\
\midrule
\multirow{5}{*}{MMRel}
 & Base & 86.57 & 82.82 & 81.47 & 86.64 & 84.37 \\
 & VCD  & 85.52 & 80.91 & 78.70 & 84.76 & 82.47 \\
 & RVE  & 86.40 & 82.82 & 81.44 & 86.47 & 84.28 \\
 & DTC  & 86.92 & 84.27 & 86.67 & 87.70 & 86.39 \\
 & \textbf{Ours} & \textbf{87.74} & \textbf{86.78}
 & \textbf{87.54} & \textbf{90.13} & \textbf{88.05} \\
\midrule
\multirow{5}{*}{SpatialEvidenceBench}
 & Base & 80.51 & 70.95 & 79.20 & 81.05 & 77.93 \\
 & VCD  & 79.89 & 71.82 & 79.05 & 82.25 & 78.25 \\
 & RVE  & 80.18 & 70.91 & 78.80 & 80.44 & 77.58 \\
 & DTC  & 79.64 & 70.69 & 77.27 & 80.15 & 76.94 \\
 & \textbf{Ours} & \textbf{83.60} & \textbf{76.76}
 & \textbf{83.02} & \textbf{83.35} & \textbf{81.68} \\
\bottomrule
\end{tabular*}
\caption{\textbf{Accuracy on relation questions} (\%).
Avg.\ is the mean across the four LVLMs. Bold marks the highest
accuracy in each column within a benchmark.}
\label{tab:main-relations}
\end{table*}

\subsection{Experimental Setup}
\label{sec:experimental-setup}

\paragraph{Models and baselines.}
We evaluate Qwen3-VL-8B, InternVL3.5-8B, Qwen3.5-9B, and Qwen3.8-27B,
four recent open-source LVLMs spanning 8B to 27B parameters. We keep
each LVLM fixed and compare with its standard prediction (Base),
visual contrastive decoding (VCD~\cite{vcd}), and two methods developed
for relation hallucinations, RVE~\cite{rve} and DTC~\cite{reefknot}.

\paragraph{Benchmarks and metric.}
Reefknot~\cite{reefknot} tests whether a model can distinguish different
relations between the same two objects in an image. Its yes/no questions
use subject--relation--object triples from Visual Genome scene graphs
and vary the relation while keeping the annotated entities fixed.
MMRel~\cite{mmrel} covers action, spatial, and comparative relations
across real and synthetic images. SpatialEvidenceBench~\cite{spatialevidencebench}
provides a controlled test of spatial reasoning. Each pair of rendered
scenes keeps the objects and question fixed while changing the target
spatial relation.

We use the yes/no subsets of Reefknot and MMRel, with 1,000 labeled
calibration questions from each, and 902 development questions from
SpatialEvidenceBench. For each benchmark, we retune VCD, RVE, and DTC
on the same labeled questions used to calibrate our method. We report
accuracy on 7,740, 12,923, and 2,750 held-out questions, respectively,
using the same test questions for every method.

\subsection{Main Results}
\label{sec:main-results}

Table~\ref{tab:main-relations} shows that our method achieves the highest
accuracy for each of the four models on all three benchmarks. Averaged
across models, the gains over standard inference are 5.84 percentage
points on Reefknot, 3.68 on MMRel, and 3.75 on SpatialEvidenceBench.
DTC is the strongest baseline on average on Reefknot and MMRel, where
our method improves on it by 5.13 and 1.66 points, respectively. On SpatialEvidenceBench, VCD achieves the highest mean accuracy among
the baselines (78.25\%). Our method reaches 81.68\%, an improvement
of 3.43 percentage points.

Our method requires no fine-tuning of the LVLM. Once the calibration
features are available, fitting the weights and intercept of the logistic regression takes 2 seconds in our implementation. At inference,
a single forward pass on the original image supplies both attention
signals and the model's decision margin. VCD~\cite{vcd} requires two forward passes per question, one on the original image and one on a distorted version. RVE~\cite{rve} modifies intermediate attention weights to emphasize
action-relevant regions, while DTC~\cite{reefknot} compares final- and
intermediate-layer predictions when answer entropy is high. For these baselines, we report test accuracy using the best settings
found on the same labeled calibration questions used by our method so it's a fair comparison.

The following ablation studies examine the contribution of each branch, the choice of attention signals, and the use of the relation span.

\subsection{Ablation Studies}
\label{sec:ablations}

\paragraph{Why use both the \textsc{Visual} and \textsc{Text} signals?}
We first examine whether each signal adds information beyond the model's
original prediction. Using the same calibration examples, we fit a logistic
regression on the model's decision margin alone, then compare it with
variants that also include the \textsc{Visual} signal, the \textsc{Text}
signal, or both. Adding either signal alone improves mean accuracy over
margin-only calibration on all three benchmarks
(Table~\ref{tab:branch-ablation}). Thus, each signal helps identify
errors that calibration of the original margin alone leaves unresolved.

\begin{table}[tb]
\centering
\small
\setlength{\tabcolsep}{2pt}
\begin{tabular*}{\columnwidth}{@{\extracolsep{\fill}}lrrr@{}}
\toprule
\textbf{Classifier inputs} & \textbf{Reefknot} & \textbf{MMRel} & \textbf{\shortstack[r]{SpatialEvidence\\Bench}} \\
\midrule
Base                     & 69.61 & 84.37 & 77.93 \\
\midrule
Margin only           & 70.53 & 86.63 & 80.41 \\
Margin + \textsc{Text}   & 74.71 & 87.34 & 80.84 \\
Margin + \textsc{Visual} & 73.72 & 87.47 & 81.15 \\
Margin + both & \textbf{75.45} & \textbf{88.05} & \textbf{81.68} \\
\bottomrule
\end{tabular*}
\caption{\textbf{Contribution of the two branches.} Mean test accuracy
(\%) across four LVLMs under same calibration.}
\label{tab:branch-ablation}
\end{table}

\begin{table}[t]
\centering
\small
\setlength{\tabcolsep}{3pt}
\begin{tabular}{lcccc}
\toprule
& \multicolumn{2}{c}{Qwen3-VL-8B}
& \multicolumn{2}{c}{InternVL3.5-8B} \\
\cmidrule(lr){2-3}\cmidrule(lr){4-5}
Method & Rank & Both & Rank & Both \\
\midrule
Margin only     & 85.30 & 65.50 & 79.77 & 50.44 \\
Margin + Text   & 88.21 & 68.20 & 82.24 & 51.09 \\
Margin + Visual & 88.86 & 69.36 & 82.53 & 54.22 \\
Margin + Both   & \textbf{89.52} & \textbf{69.80}
                & \textbf{83.92} & \textbf{57.13} \\
\bottomrule
\end{tabular}
\caption{\textbf{Paired evaluation on SpatialEvidenceBench.}
Accuracy (\%) on 1,374 same-question image pairs with opposite GT labels.
Rank measures whether the GT-Yes image receives a higher Yes score
(ties count as failures); Both requires correct answers on both images.
All methods use frozen configurations calibrated on the same 902 development questions.}
\label{tab:spatial-paired}
\end{table}

We next examine whether the two signals provide complementary information.
The \textsc{Visual} signal measures how strongly the relation span attends
to the image, while the \textsc{Text} signal measures how strongly the
answer position attends back to that span. Combining them yields the
highest mean accuracy on all three benchmarks, exceeding the stronger
single branch by 0.74 points on Reefknot, 0.58 on MMRel, and 0.53 on
SpatialEvidenceBench. Relative to margin-only calibration, the corresponding
gains are 4.92, 1.42, and 1.27 percentage points, suggesting
that the two directions of attention capture partly distinct information whose contribution varies across models.

We then test whether the two signals help the model distinguish between
two images when the question is held fixed. For each of 1,374 image
pairs from SpatialEvidenceBench, the same relation holds in one image
and is false in the other. As shown in Table~\ref{tab:spatial-paired},
adding both signals to the decision margin improves within-pair ranking
accuracy from 85.30\% to 89.52\% for Qwen3-VL-8B and from 79.77\% to
83.92\% for InternVL3.5-8B. It also increases the fraction of pairs
for which both answers are correct, from 65.50\% to 69.80\% and from
50.44\% to 57.13\%, respectively. For both LVLMs, combining the two signals yields higher accuracy
on both metrics than using either signal alone. All four gains over
margin-only calibration are significant under Holm-corrected paired
McNemar tests ($p<0.001$). Because changing the decision threshold
cannot alter which image receives the higher score, the ranking gains
show that the attention signals help distinguish which image supports
the stated relation.

\paragraph{How do our signals compare with existing methods for detecting relation hallucinations?}
Existing methods extract signals from intermediate model representations
to detect hallucinations. Many were developed to identify unsupported
object mentions. A relation, however, can be false even when both objects
are present, so a score that detects object hallucinations may be less
effective at detecting relation hallucinations.

We compare our relation-span attention signals with seven existing
scores adapted to the same relation questions
(Table~\ref{tab:feature-auroc}). We measure AUROC on held-out questions,
treating visually supported relations as positives. For each branch, we
select one head and its score direction on the calibration set. We
evaluate the \textsc{Visual} and \textsc{Text} scores from
Eq.~\eqref{eq:relation-attention-signals}, along with the mean of the two
scores after standardizing each on the calibration set. This comparison
evaluates the attention signals independently of the model's decision
margin and the fitted fusion classifier.

Averaged across the four models, both the \textsc{Text} score and the
equal-weight mean outperform all seven baselines on each benchmark. On Reefknot,
adding \textsc{Visual} to \textsc{Text} raises mean AUROC from 0.7306 to
0.7456, compared with 0.7060 for the strongest baseline, ContextualLens.
On MMRel, \textsc{Text} alone achieves the highest mean AUROC of 0.8439,
compared with 0.7109 for GLSim. Across both benchmarks, our method achieves higher AUROC than all seven baselines for detecting relation hallucinations.
\begin{table}[tb]
\centering
\small
\setlength{\tabcolsep}{3pt}
\begin{tabular*}{\columnwidth}{@{\extracolsep{\fill}}lrr@{}}
\toprule
\textbf{Score} & \textbf{Reefknot} & \textbf{MMRel} \\
\midrule
VAR            & 0.6921 & 0.6694 \\
SVAR           & 0.6556 & 0.6167 \\
GLSim          & 0.6801 & 0.7109 \\
CORAL          & 0.5013 & 0.5169 \\
IC             & 0.5069 & 0.5012 \\
ContextualLens & 0.7060 & 0.6270 \\
InsLen         & 0.5798 & 0.5411 \\
\midrule
\multicolumn{3}{@{}l}{\emph{Our relation-span scores}} \\
\textsc{Visual}   & 0.6627 & 0.6867 \\
\textsc{Text}     & 0.7306 & \textbf{0.8439} \\
Equal-weight mean & \textbf{0.7456} & 0.8263 \\
\bottomrule
\end{tabular*}
\caption{\textbf{AUROC of internal scores.} Entries are means across
four LVLMs. All methods use the same calibration/test questions.}
\label{tab:feature-auroc}
\end{table}

\paragraph{Why use the relation span as a shared anchor for both signals?}
The relation span names the two entities and specifies the relation the
model must judge. Using the same tokens in both branches ties the signals
to that claim: the \textsc{Visual} branch measures the attention these
tokens assign to the image, and the \textsc{Text} branch measures the
attention they receive from the answer position.

To test whether the choice of tokens matters, we compare the relation span
with an equal number of tokens sampled at random from the same question.
We evaluate Qwen3-VL-8B and InternVL3.5-8B on Reefknot and MMRel,
calibrating both conditions on the same 1,000 questions per benchmark
and averaging the random-token results over three seeds.

\begin{table}[tb]
\centering
\small
\setlength{\tabcolsep}{2pt}
\begin{tabular*}{\columnwidth}{@{\extracolsep{\fill}}llrrr@{}}
\toprule
\textbf{Dataset} & \textbf{Model} & \textsc{Text} & \textsc{Visual} & \textbf{Both} \\
\midrule
Reefknot & Qwen3-VL-8B    & $+6.47$ & $+3.18$ & $+6.71$ \\
         & InternVL3.5-8B & $+5.68$ & $+5.83$ & $+6.95$ \\
\midrule
MMRel    & Qwen3-VL-8B    & $+0.86$ & $-0.04$ & $+0.85$ \\
         & InternVL3.5-8B & $+0.23$ & $+2.32$ & $+2.25$ \\
\bottomrule
\end{tabular*}
\caption{\textbf{Effect of using the relation span.} Each entry is
span accuracy minus mean random-token accuracy, in percentage points.}
\label{tab:triplet-random-ablation-full}
\end{table}

Using the relation span yields higher accuracy in 11 of 12 comparisons
(Table~\ref{tab:triplet-random-ablation-full}). When both signals are
combined, the relation span outperforms random tokens for both models on
both benchmarks. The gains range from 0.85 to 6.95 percentage points,
and the image-level paired bootstrap 95\% confidence interval excludes
zero in all four cases.

\section{Conclusion}

We propose a lightweight method for mitigating relation hallucinations
in LVLMs. It refines the model's original judgment using two attention
signals anchored to the relation stated in the question. One measures
how the relation span attends to the image, and the other measures how
the model attends back to that span when predicting its answer. We can use both signals to correct the model's judgment
in a single forward pass.

Across four open-source LVLMs and three benchmarks, our method
outperforms standard inference and all three mitigation baselines.
The ablations show that each signal improves on calibrating the model's
decision margin alone, and that combining them yields the highest mean
accuracy on each benchmark. These results indicate that the two signals
capture complementary evidence that the model's original judgment only
partly reflects.

\section*{LLM Usage Statement}
We used OpenAI ChatGPT and Codex to discuss experimental controls and
ablations, identify relevant literature, and help draft and revise
portions of the manuscript, including the discussion of experimental
results. We also used these tools to format tables in LaTeX and edit
figure captions.
\clearpage
{\small\bibliographystyle{ieeenat_fullname}\bibliography{references}}
\end{document}